\documentclass[conference]{IEEEtran}
\usepackage{amsmath}
\usepackage{amssymb}
\usepackage{booktabs}
\usepackage{multirow}
\usepackage{graphicx}
\usepackage{microtype}
\usepackage{cite}
\usepackage{xurl}
\usepackage[hidelinks]{hyperref}
\usepackage{xcolor}


\title{Leveraging Similar Patient Context from Longitudinal EHRs to Enhance LLM Clinical Prediction}

\author{\IEEEauthorblockN{\normalfont\fontsize{9}{10}\selectfont
\begin{tabular}{@{}c@{}}
\makebox[.306\textwidth][c]{\begin{tabular}[t]{@{}c@{}}
{\fontsize{11}{12}\selectfont Zijian Xu}\\[2pt]
Department of Health Outcomes\\
\& Biomedical Informatics\\
University of Florida\\
Gainesville, FL, USA\\
xu.zijian@ufl.edu
\end{tabular}}%
\hspace{0.017\textwidth}%
\makebox[.306\textwidth][c]{\begin{tabular}[t]{@{}c@{}}
{\fontsize{11}{12}\selectfont Hongyu Chen}\\[2pt]
Department of Health Outcomes\\
\& Biomedical Informatics\\
University of Florida\\
Gainesville, FL, USA\\
hongyuchen1@ufl.edu
\end{tabular}}%
\hspace{0.017\textwidth}%
\makebox[.306\textwidth][c]{\begin{tabular}[t]{@{}c@{}}
{\fontsize{11}{12}\selectfont Qi Xu}\\[2pt]
Department of Health Outcomes\\
\& Biomedical Informatics\\
University of Florida\\
Gainesville, FL, USA\\
qixu@ufl.edu
\end{tabular}}\\\noalign{\vskip 9pt}
\makebox[.306\textwidth][c]{\begin{tabular}[t]{@{}c@{}}
{\fontsize{11}{12}\selectfont Piyush Vilas Chaudhari}\\[2pt]
Department of\\
Biostatistics\\
University of Florida\\
Gainesville, FL, USA\\
piyushchaudhari@ufl.edu
\end{tabular}}%
\hspace{0.017\textwidth}%
\makebox[.306\textwidth][c]{\begin{tabular}[t]{@{}c@{}}
{\fontsize{11}{12}\selectfont Mei Liu}\\[2pt]
Department of Health Outcomes\\
\& Biomedical Informatics\\
University of Florida\\
Gainesville, FL, USA\\
mei.liu@ufl.edu
\end{tabular}}%
\end{tabular}}}

\begin{document}
\maketitle

\begin{abstract}
Large language models (LLMs) can analyze textualized longitudinal electronic health records (EHRs), but their predictions are sensitive to the information provided as context. We investigated whether retrieving clinically relevant historical patients provides high quality, patient-specific context that improves clinical prediction. Using MIMIC-IV v2.2, we evaluated prolonged hospital length of stay of seven days or longer (LongLOS) and intensive care unit transfer after a 24-hour observation window (ICUTransfer). A clinical foundation model generated longitudinal embeddings to retrieve similar patients. Gemma-4 26B and Nemotron-3-Super 120B remained frozen during inference. On 4,000 held-out admissions per task, we compared inference from the target patient's documentation alone, from that documentation with similar patient outcomes, and from that documentation with full similar patient records and outcomes. Longitudinal embedding retrieval achieved the highest positive-query precision at five among the evaluated retrievers, reaching 0.490 for LongLOS and 0.433 for ICUTransfer. With full similar patient context, Gemma and Nemotron achieved area under the receiver operating characteristic curve (AUROC)/area under the precision--recall curve (AUPRC) values of 0.741/0.393 and 0.740/0.396 for LongLOS and 0.831/0.446 and 0.827/0.419 for ICUTransfer, respectively. Both models improved over inference from patient documentation alone on both tasks. Full context provided additional gains over similar patient outcomes alone for ICUTransfer and smaller gains for LongLOS. These findings show that relevant historical patient records provide useful case-level context for LLM clinical prediction.
\end{abstract}


\section{Introduction}

Large language models (LLMs) provide a flexible interface for synthesizing textualized longitudinal electronic health records (EHRs) and performing clinical assessment and prognostic reasoning without requiring a separately designed prediction architecture for every task \cite{hegselmann2023tabllm}.
Their predictions, however, depend strongly on the information supplied at inference time \cite{zhu2024prompting,chen2024clinicalbench,kruse2025temporal}.
This dependence is particularly important in clinical settings, where interpretation of the current patient requires consideration of previous diagnoses, physiological trends, treatments, and changes in clinical state.
Providing patient-specific context that supports these comparisons may therefore improve the reliability of LLM-based clinical prediction.

In-context inference allows LLMs to use task instructions and supporting evidence supplied at prediction time \cite{brown2020language}.
Previous studies have evaluated LLM prediction from textualized EHRs with limited or predetermined contextual examples, but performance has remained modest or inconsistent across clinical tasks \cite{hegselmann2023tabllm,zhu2024prompting,chen2024clinicalbench}.
The value of contextual information is unlikely to be uniform across patients.
A historical case is most informative when its longitudinal clinical characteristics and temporal patterns correspond to those of the current patient at the prediction time.
Appropriately selected historical patients could therefore provide case-level clinical experience for comparing disease trajectories, treatments, and early indications of deterioration or recovery.

Knowledge-augmented approaches have attempted to improve clinical prediction by retrieving biomedical literature, medical concepts, ontologies, or knowledge graphs \cite{xu2024ramehr,zhu2024emerge,jiang2024graphcare,jiang2025kare}.
Although these resources provide useful general medical knowledge, their construction and integration can require additional knowledge infrastructure, specialized processing, or multistage model development.
Moreover, these approaches have not fully used the historical patient records already accumulated within EHR systems as case-level context for comparing a current patient with prior longitudinal clinical courses.
Historical patient records contain both clinical observations and known outcomes and may therefore provide a direct source of patient-specific reference information for LLM inference \cite{zhao2023pmcpatients,zhu2024realm,cao2026ehrrag}.

Identifying useful historical cases remains challenging because longitudinal EHRs are heterogeneous, temporally irregular, and contain large volumes of information whose relevance varies with the prediction task and prediction time \cite{jensen2012mining,hripcsak2013next,shickel2018deep,rajkomar2018scalable,xu2025akidrift}.
Earlier EHR prediction systems relied on handcrafted features and outcome-specific machine-learning pipelines.
Subsequent sequence models and self-supervised pretraining approaches learned reusable representations from structured clinical events \cite{miotto2016deep,choi2016retain,choi2017gram,ma2017dipole,li2020behrt,rasmy2021medbert}.
Disease-specific and trajectory-aware models have further demonstrated the value of representing biomarkers, diagnosis interactions, and disease progression in longitudinal prediction \cite{xu2026biomarkeraki,li2026dtbehrt}.
Clinical Language Model-Based Representations (CLMBR) similarly encode long sequences of structured clinical events into dense representations of a patient's longitudinal history \cite{steinberg2021language,wornow2023ehrshot}.
Such representations provide a potential mechanism for retrieving historical patients whose clinical courses are relevant to a particular prediction problem \cite{li2025autoencoder,li2025smart}.

Motivated by case-based clinical reasoning \cite{schmidt1990cognitive,kolodner1992introduction,aamodt1994case}, we investigate two questions:
\begin{enumerate}
    \item Can longitudinal EHR embeddings identify historical patients whose records provide useful in-context evidence for clinical prediction?
    \item Can LLMs use the clinical records and known outcomes of retrieved similar patients to improve clinical prediction?
\end{enumerate}

To answer these questions, we use a clinical foundation model to embed longitudinal clinical events and retrieve similar historical patients. Their clinical records and known outcomes are then provided as reference context for LLM inference. The LLMs are kept frozen while the retrieved information is incorporated through prompting at inference time. We evaluate this approach using Gemma-4 26B and Nemotron-3-Super 120B on two downstream tasks from MIMIC-IV v2.2: prolonged hospital length of stay ($\geq 7$ days; LongLOS) and intensive care unit transfer after a 24-hour observation window (ICUTransfer). For each model and task, we compare inference using the patient document alone, the patient document with similar patient outcomes, and the patient document with full similar patient context.

Our contributions are threefold. First, we evaluate whether retrieved similar patient information improves LLM prediction across two models, two clinical tasks, and three context conditions. Second, we evaluate longitudinal embedding retrieval against multiple patient retrieval approaches. Third, we analyze successful and unsuccessful cases to examine how retrieved clinical records can alter the LLM's interpretation of the current patient and its final prediction.

\section{Methods}

Figure~\ref{fig:overview} presents the overall framework. For each newly admitted patient, a clinical foundation model converts the available longitudinal clinical events into an embedding and retrieves clinically similar historical patients. Their clinical records and known outcomes are then provided as reference context for the LLM to perform case-based clinical inference for the downstream prediction task.

\subsection{Problem formulation}

For a clinical prediction task $t$, we represent admission $i$ as
\begin{equation}
P_i^{(t)} = \left(E_i, D_i, y_i^{(t)}\right),
\end{equation}
where $E_i=(e_{i1},\ldots,e_{in_i})$ is the temporally ordered sequence of structured clinical events available by the prediction time. Each event $e_{ik}$ records a clinical code, its associated value and unit when applicable, and a timestamp. $D_i$ is a readable clinical document constructed from $E_i$, and $y_i^{(t)}\in\{0,1\}$ is the task outcome observed after the prediction time.
The historical reference set $\mathcal{R}^{(t)}$ contains task-eligible admissions with known outcomes, while a target admission $q$ is represented only by information available at its prediction time.
The objective is to estimate the target risk $p(y_q^{(t)}=1)$ using the target record and patient-level context selected from $\mathcal{R}^{(t)}$.

\subsection{Longitudinal embedding retrieval}

For each prediction task, we independently adapted both the clinical foundation model and the text retrieval model using the corresponding task outcome labels. The resulting longitudinal embedding retriever $f_{\theta_t}$ aggregates the event sequence into a task-specific patient representation
\begin{equation}
H_i^{(t)} = f_{\theta_t}(E_i).
\end{equation}
The representation is L2-normalized for patient retrieval:
\begin{equation}
z_i^{(t)} = \frac{H_i^{(t)}}{\lVert H_i^{(t)} \rVert_2}.
\end{equation}
For target admission $q$ and reference admission $i$, similarity is calculated as
\begin{equation}
s_{qi}^{(t)} = {z_q^{(t)}}^\top z_i^{(t)}.
\end{equation}
Admissions are ranked by this similarity after excluding admissions belonging to the same patient as the target.
The resulting neighbor set $\mathcal{N}_K^{(t)}(q)$ contains the $K$ highest-ranked eligible historical admissions.

\subsection{Similar patient context for frozen LLM inference}

\begin{figure*}[t]
\centering
\includegraphics[width=\textwidth]{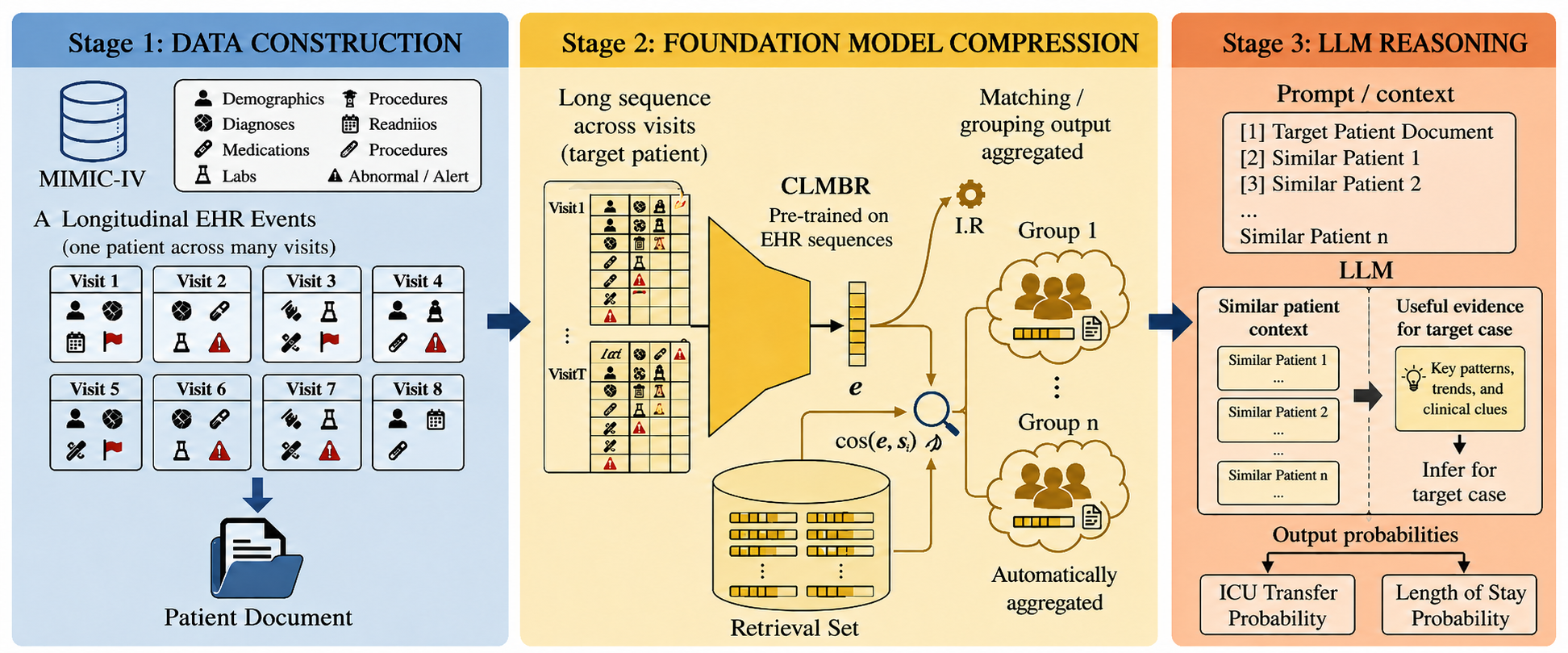}
\caption{Overview of the similar patient prediction framework. Stage 1: each patient's information is derived from longitudinal structured EHR events. Stage 2: a clinical foundation model converts each patient's longitudinal clinical events into an embedding, which is used to retrieve similar historical patients from the reference set. Stage 3: the current patient's information and the retrieved patients' longitudinal records, similarity scores, and known outcomes are provided as context to the LLM, which performs case-based clinical comparison and estimates the probability of the target patient's downstream outcome.}
\label{fig:overview}
\end{figure*}

Each retrieved admission $j\in\mathcal{N}_K^{(t)}(q)$ contributes its clinical document $D_j$, observed outcome $y_j^{(t)}$, and similarity $s_{qj}^{(t)}$ to the target context.
For the Top-$K$ context
\begin{equation}
\mathcal{C}_q^{(t)} = \left\{\left(D_j,y_j^{(t)},s_{qj}^{(t)}\right):j\in\mathcal{N}_K^{(t)}(q)\right\},
\end{equation}
a frozen LLM compares the target document $D_q$ with the retrieved cases and estimates
\begin{equation}
\widehat{p}_q^{(t)} = g_{\phi}\left(D_q,\mathcal{C}_q^{(t)}\right),
\end{equation}
where $\phi$ remains unchanged across tasks.
Quantitative evaluation used a single prompt for each prediction route with deterministic decoding at temperature zero.
The assistant prefix ended with \texttt{Final Answer:}, and no free-text reasoning was generated before scoring.
The model was constrained to the one-token answer candidates Yes and No, and the prediction score was calculated from their normalized next-token log probabilities:
\begin{equation}
p(\mathrm{Yes}) = \frac{\exp(\ell_{\mathrm{Yes}})}
{\exp(\ell_{\mathrm{Yes}})+\exp(\ell_{\mathrm{No}})}.
\end{equation}
This score was used to calculate AUROC and AUPRC.
Figure~\ref{fig:overview} summarizes the patient retrieval and context-based prediction framework.

\section{Experiments}

\subsection{Data source, cohorts, and outcomes}

We used MIMIC-IV v2.2 \cite{johnson2023mimiciv}.
Patient admissions discharged before the 24-hour prediction time were excluded.
For ICUTransfer, admissions with any ICU entry at or before the prediction time were also excluded, and the outcome was defined as a subsequent ICU entry before discharge.
LongLOS was defined as a total hospital stay of at least seven days.

Admissions were represented as temporally ordered structured events including demographics, diagnoses, procedures, medications, laboratory measurements, and vital signs.
Patient documents followed the longitudinal structured EHR textualization framework of Zhu et al. \cite{zhu2024prompting}, with the template shown in Appendix~\ref{app:patient_document}.

We organized the patient-level splits according to their experimental roles. The retriever training/reference, validation, and testing sets contained 264,926, 33,084, and 33,268 admissions, respectively. A fixed few-shot reasoning test set contained 4,000 admissions for each task.

For both tasks, prediction was performed 24 hours after hospital admission, and events recorded after this time were excluded from model input and retrieval embeddings.

\subsection{Model settings}

We used \path{StanfordShahLab/mamba-tiny-16384-clmbr} as the structured EHR encoder \cite{steinberg2021language,wornow2023ehrshot}.
The encoder was adapted independently for LongLOS and ICUTransfer using the corresponding outcome labels from the 264,926 retriever training/reference admissions. The text retrieval model was likewise adapted independently for each task using the same labeled admissions.
LLM inference used \path{Gemma-4-26B-A4B-it} and \path{NVIDIA-Nemotron-3-Super-120B-A12B-FP8}. Both LLMs remained frozen during downstream inference.

\subsection{Evaluation}

Retrieval performance was evaluated using positive-query precision at five (P@5), hit rate at five (Hit@5), and mean average precision at five (mAP@5).
Downstream prediction performance was evaluated using AUROC and AUPRC.

\section{Results}

\subsection{Task-adapted longitudinal embeddings improve patient retrieval}

\begin{figure}[t]
\centering
\includegraphics[width=\columnwidth]{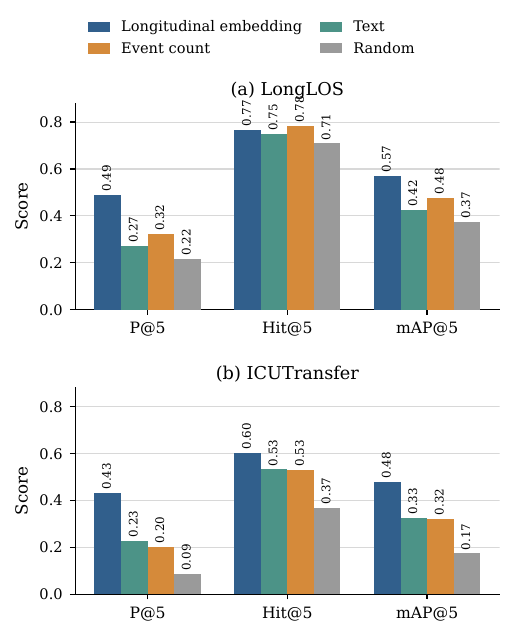}
\caption{Patient retrieval performance on the retriever test set. The longitudinal embedding and text retrievers were adapted independently for each task; P@5, Hit@5, and mAP@5 are computed for positive queries.}
\label{fig:retrieval}
\end{figure}

We compared task-adapted longitudinal embedding retrieval with text retrieval, event-count retrieval, and random retrieval using P@5, Hit@5, and mAP@5 among outcome-positive queries (Figure~\ref{fig:retrieval}). For ICUTransfer, task-adapted longitudinal embedding retrieval achieved the highest scores across all three metrics, with a P@5 of 0.433, a Hit@5 of 0.603, and an mAP@5 of 0.480. Compared with text retrieval, it improved P@5, Hit@5, and mAP@5 by 89.1\%, 13.3\%, and 47.4\%, respectively. Compared with event-count retrieval, the corresponding improvements were 113.2\%, 13.7\%, and 48.8\%. Compared with random retrieval, the improvements were 401.2\%, 63.2\%, and 176.3\%, respectively. For LongLOS, task-adapted longitudinal embedding retrieval achieved a P@5 of 0.490, a Hit@5 of 0.767, and an mAP@5 of 0.572. Compared with text, event-count, and random retrieval, respectively, the relative changes were 81.2\%, 52.5\%, and 126.1\% for P@5; 2.4\%, $-2.1\%$, and 8.1\% for Hit@5; and 34.8\%, 19.9\%, and 52.7\% for mAP@5.

\subsection{Similar patient evidence improves LLM prediction}

Using similar patients identified through task-adapted longitudinal embedding retrieval, we evaluated downstream prediction on fixed test cohorts for ICUTransfer and LongLOS with two local LLMs, Gemma-4 26B and Nemotron-3-Super 120B (Table~\ref{tab:llm_main}).

For ICUTransfer, Gemma-4 and Nemotron-3-Super achieved AUROC/AUPRC values of 0.831/0.446 and 0.827/0.419, respectively, with full similar patient context. Compared with patient document only, Gemma-4 improved AUROC by 0.125 (17.7\%) and AUPRC by 0.220 (97.3\%), while Nemotron improved AUROC by 0.149 (22.0\%) and AUPRC by 0.269 (178.4\%). Compared with patient document with similar patient outcomes, Gemma-4 further improved AUROC by 0.017 (2.1\%) and AUPRC by 0.044 (10.9\%), while Nemotron improved AUROC by 0.004 (0.5\%) and AUPRC by 0.018 (4.4\%).

For LongLOS, Gemma-4 and Nemotron-3-Super achieved AUROC/AUPRC values of 0.741/0.393 and 0.740/0.396, respectively, with full similar patient context. Compared with patient document only, Gemma-4 improved AUROC by 0.078 (11.7\%) and AUPRC by 0.032 (8.9\%), while Nemotron improved AUROC by 0.097 (15.1\%) and AUPRC by 0.107 (36.9\%). Compared with patient document with similar patient outcomes, Gemma-4 improved AUROC by 0.009 (1.2\%) and AUPRC by 0.001 (0.1\%), while Nemotron improved AUROC by 0.001 (0.2\%) and AUPRC by 0.001 (0.3\%).

\begin{table*}[t]
\caption{Clinical outcome prediction using the patient document only, similar patient outcomes, or full similar patient context.}
\label{tab:llm_main}
\centering
\footnotesize
\setlength{\tabcolsep}{5pt}
\begin{tabular}{lllrr}
\toprule
\textbf{Task} & \textbf{Model} & \textbf{Prediction route} & \textbf{AUROC} & \textbf{AUPRC} \\
\midrule
\multirow{6}{*}{ICUTransfer}
 & \multirow{3}{*}{Gemma-4 26B}
 & Patient document only & 0.7063 & 0.2259 \\
 & & Patient document with similar patient outcomes & 0.8140 & 0.4019 \\
 & & Patient document with full similar patient context & \textbf{0.8310} & \textbf{0.4457} \\
\cmidrule(lr){2-5}
 & \multirow{3}{*}{Nemotron-3-Super 120B}
 & Patient document only & 0.6776 & 0.1507 \\
 & & Patient document with similar patient outcomes & 0.8224 & 0.4019 \\
 & & Patient document with full similar patient context & \textbf{0.8268} & \textbf{0.4194} \\
\midrule
\multirow{6}{*}{LongLOS}
 & \multirow{3}{*}{Gemma-4 26B}
 & Patient document only & 0.6632 & 0.3607 \\
 & & Patient document with similar patient outcomes & 0.7320 & 0.3921 \\
 & & Patient document with full similar patient context & \textbf{0.7407} & \textbf{0.3926} \\
\cmidrule(lr){2-5}
 & \multirow{3}{*}{Nemotron-3-Super 120B}
 & Patient document only & 0.6430 & 0.2894 \\
 & & Patient document with similar patient outcomes & 0.7387 & 0.3950 \\
 & & Patient document with full similar patient context & \textbf{0.7400} & \textbf{0.3962} \\
\bottomrule
\end{tabular}
\end{table*}

\subsection{Case analysis illustrates changes in inference with similar patient context}

\begin{figure*}[t]
\centering
\includegraphics[width=\textwidth]{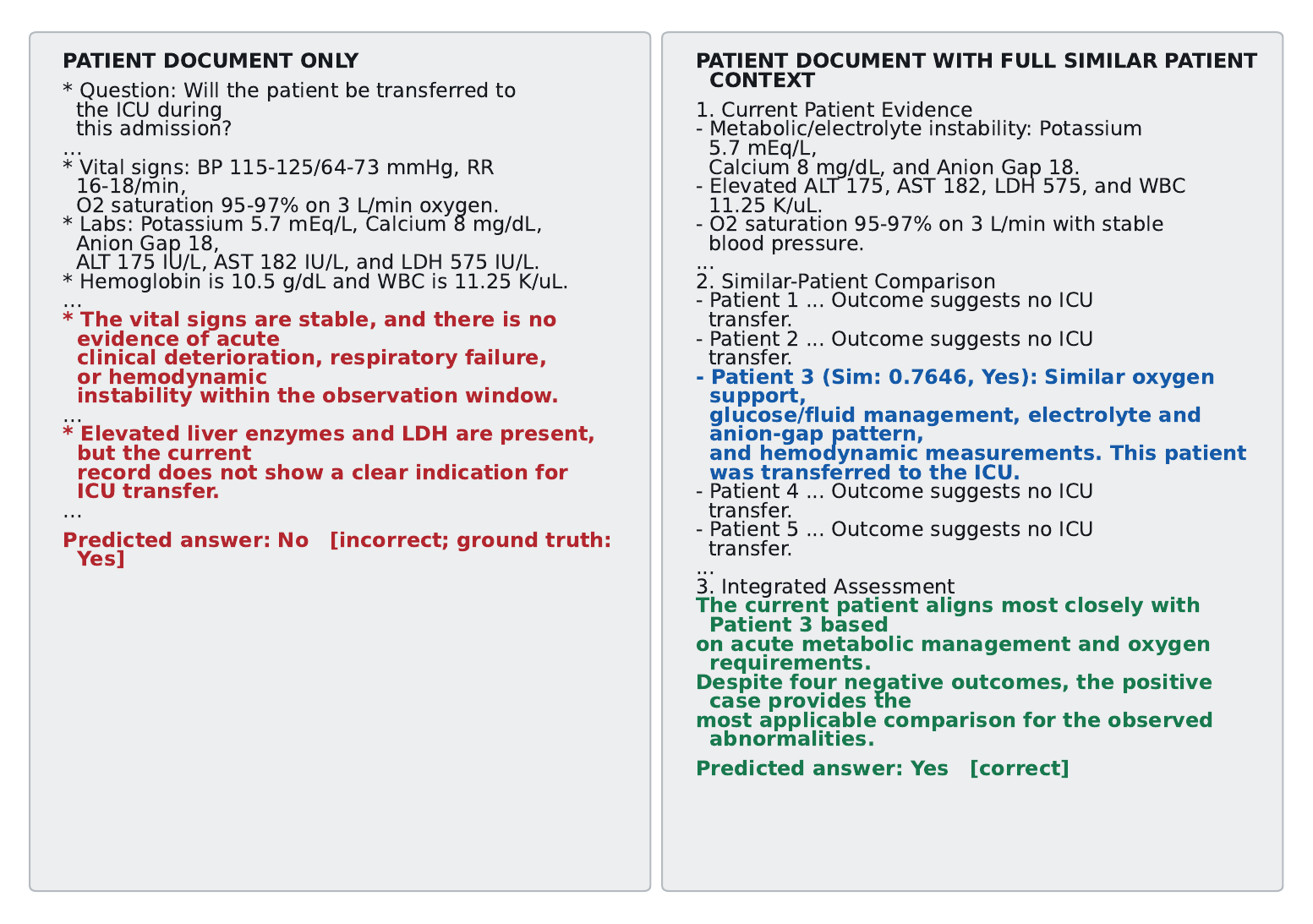}
\caption{Qualitative ICUTransfer reasoning audit using Gemma-4 26B. The left panel uses the patient document only, and the right panel uses the patient document with full similar patient context.}
\label{fig:case_icu}
\end{figure*}

To examine how similar patient context changed model inference relative to patient document only, we analyzed one corrected prediction and one failure using structured reasoning audits generated after the scored predictions were fixed. The audits were used for qualitative analysis only and did not contribute to prediction probabilities or evaluation metrics. In the ICUTransfer case shown in Figure~\ref{fig:case_icu}, using the patient document only, the LLM interpreted stable blood pressure and oxygen saturation despite supplemental oxygen, elevated liver enzymes, and metabolic abnormalities as insufficient evidence of subsequent ICU transfer and incorrectly predicted no transfer. With full similar patient context, the model selected the only ICUTransfer-positive retrieved patient as its most applicable reference, citing similarities in oxygen requirements, electrolyte and anion-gap profiles, glucose and fluid management, and hemodynamic measurements. Based on this comparison, the model changed its prediction to ICU transfer, matching the observed outcome.

\begin{figure*}[t]
\centering
\includegraphics[width=\textwidth]{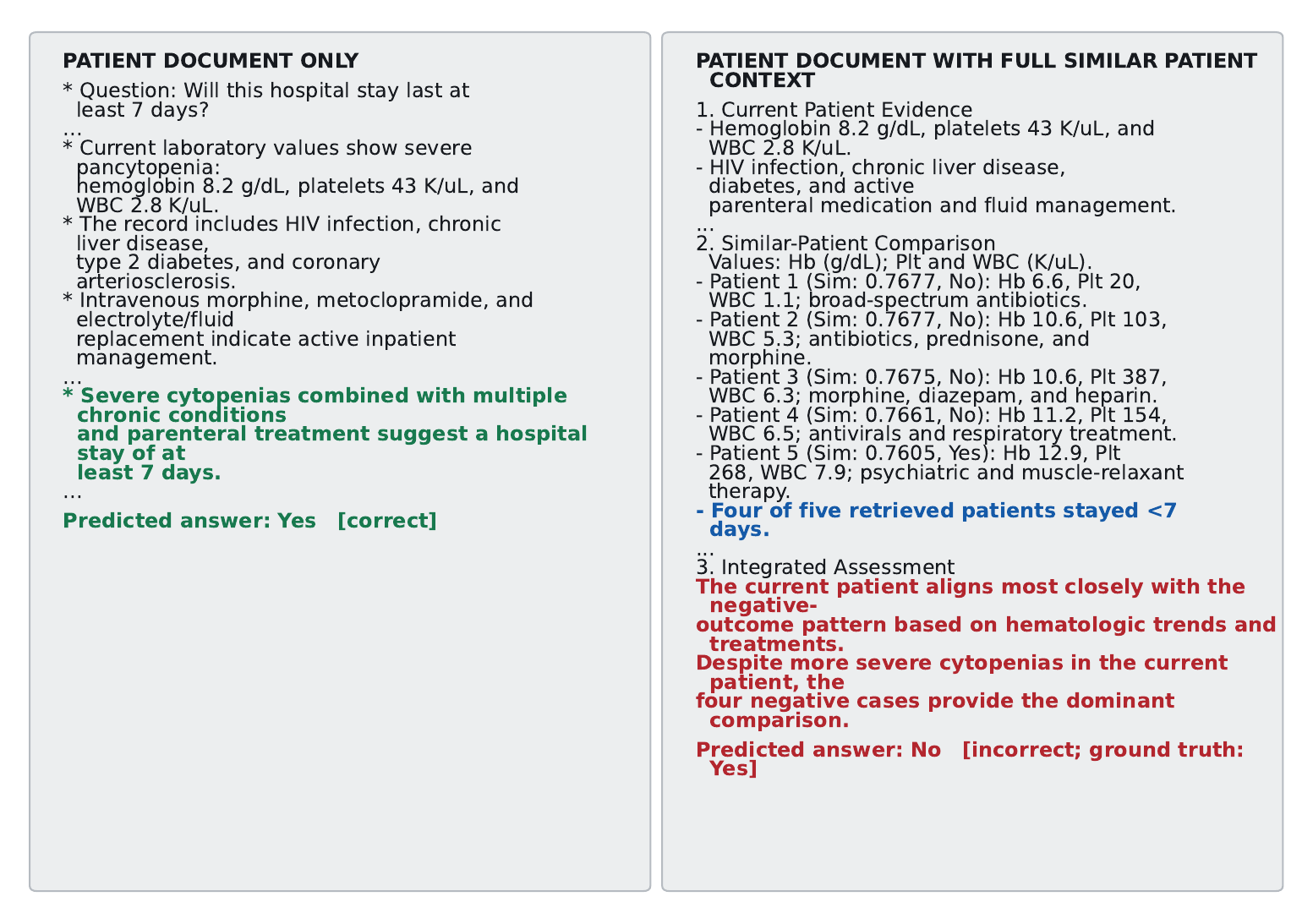}
\caption{Qualitative LongLOS failure-case audit using Gemma-4 26B. The left panel uses the patient document only, and the right panel uses the patient document with full similar patient context.}
\label{fig:case_longlos}
\end{figure*}

The LongLOS case in Figure~\ref{fig:case_longlos} shows a failure in the opposite direction. Using the patient document only, the LLM identified severe anemia, thrombocytopenia, leukopenia, multiple chronic conditions, and active parenteral treatment and correctly predicted a stay of at least seven days. With full similar patient context, it compared the current patient with five retrieved patients whose similarity scores ranged from 0.761 to 0.768. Four of the five retrieved patients had stays shorter than seven days. The model aligned the current patient with this negative-outcome pattern based on hematologic trends and treatments and predicted a stay shorter than seven days, which did not match the observed outcome.

\section{Discussion}

In this study, we developed and evaluated an approach for improving LLM-based clinical prediction by providing relevant historical patients as in-context information. The approach uses a clinical foundation model to embed longitudinal clinical events and retrieve patients whose outcomes and clinical records can be provided as context for LLM inference. We found that task-adapted longitudinal embedding retrieval achieved the strongest overall retrieval performance across ICUTransfer and LongLOS. Providing similar patient information improved prediction over patient document only for both LLMs and both tasks. The additional value of complete patient records was task dependent: full similar patient context clearly outperformed similar patient outcomes alone for ICUTransfer, whereas the two context settings performed similarly for LongLOS. Case analyses further showed that complete retrieved records could change the LLM's interpretation of the current patient's condition, either correcting a prediction or introducing an error.

The retrieval results indicate that the task-adapted longitudinal embedding retriever was more effective than the evaluated text and event-count retrievers at identifying historical patients with similar longitudinal clinical courses. For ICUTransfer, it approximately doubled P@5 relative to both comparison methods, while for LongLOS it improved P@5 by 81.2\% over text retrieval and 52.5\% over event-count retrieval. Event-count retrieval represents the occurrence of clinical events but does not retain their temporal relationships, whereas text retrieval serializes heterogeneous clinical events into a long sequence of uniformly treated words, which can weaken their structured and temporal relationships. In contrast, the clinical foundation model encoder is pretrained directly on clinical event tokens to aggregate long event sequences and compress longitudinal relationships across visits into dense patient representations. Both neural retrievers were adapted independently for each task using the same labeled admissions.

The downstream results further show that patients identified through task-adapted longitudinal embedding retrieval can provide useful in-context information for LLM inference. For ICUTransfer, providing the complete records of retrieved patients increased AUROC/AUPRC by 17.7\%/97.3\% and 22.0\%/178.4\% relative to patient document only for the two models, respectively. Compared with providing similar patient outcomes alone, the additional gains were 2.1\%/10.9\% and 0.5\%/4.4\%, respectively. The retrieved records allowed the LLM to use historical cases as case-level clinical experience by comparing their clinical states, treatments, and laboratory patterns together with their known outcomes. In the ICUTransfer case shown in Figure~\ref{fig:case_icu}, the LLM initially predicted no ICU transfer after observing stable blood pressure and oxygen saturation despite 3 L/min oxygen support, elevated liver enzymes, hyperkalemia, and an increased anion gap. With full similar patient context, the model recognized that the only retrieved patient who was subsequently transferred to the ICU shared comparable oxygen requirements, electrolyte and anion-gap profiles, glucose and fluid management, and hemodynamic measurements with the current patient. Based on this comparison, the model changed its prediction to ICU transfer, matching the observed outcome.

For LongLOS, full similar patient context increased AUROC/AUPRC by 11.7\%/8.9\% and 15.1\%/36.9\% relative to patient document only for the two models, respectively, while the performance difference from similar patient outcomes alone was small. This limited additional gain suggests that the retrieved outcomes provided most of the usable signal and that complete records did not consistently help the LLM distinguish clinically important differences between the current and retrieved patients. As shown in Figure~\ref{fig:case_longlos}, the LLM correctly predicted a stay of at least seven days from the patient document based on severe anemia, thrombocytopenia, leukopenia, multiple chronic conditions, and active parenteral treatment. With full similar patient context, it compared the current hematologic abnormalities with five retrieved patients whose similarity scores ranged from 0.761 to 0.768. Because four of these patients had stays shorter than seven days, the model gave greater weight to the retrieved outcome pattern and changed to an incorrect shorter-stay prediction despite the current patient's severe cytopenias.

\raggedbottom
Taken together, our approach uses longitudinal patient embeddings to identify relevant historical cases and enables LLMs to use their outcomes and clinical records as case-level context to strengthen case-based inference. This combination connects supervised adaptation of longitudinal EHR representations with inference using frozen LLMs, allowing historical patient experience to inform predictions through inference-time context.

This study has several limitations.
First, CLMBR was developed using EHR data from Stanford Medicine, where clinical practices and recording patterns may differ from those of other healthcare systems. Although an official interface is provided to convert MIMIC-IV into the required data format, format conversion cannot fully account for differences in clinical practice, coding behavior, and documentation patterns across institutions. These differences may limit the portability of the learned representations and make it more difficult to generalize this approach to additional healthcare centers.
Second, retrieved patients provide case-level experience for LLM inference, but computational similarity does not constitute validated clinical evidence. The LongLOS failure case also shows that retrieved outcomes can override important current-patient evidence. Clinical relevance therefore requires expert evaluation, and retrieved cases cannot replace established guidelines or controlled studies.
Third, this retrospective evaluation remains preliminary, and external and prospective validation is required before clinical deployment.

In conclusion, longitudinal embeddings generated by a clinical foundation model identified relevant historical patients whose clinical records and outcomes strengthened LLM case-based inference for clinical prediction.

\noindent\begin{minipage}{\columnwidth}
\section*{Ethics statement}

MIMIC-IV contains de-identified patient data collected under a data-sharing initiative reviewed by the Institutional Review Board of Beth Israel Deaconess Medical Center, which approved the data sharing and granted a waiver of informed consent. This study involved secondary analysis of de-identified data accessed under the PhysioNet Credentialed Health Data License, with no patient contact or access to identifiable private information. Separate institutional review was not conducted because the study used only previously collected, de-identified data.

\end{minipage}\par

\section*{Data availability}

MIMIC-IV v2.2 is available through PhysioNet to credentialed users who complete the required training and data-use agreement.

\section*{Code availability}

To preserve anonymity during double-blind review, we omit the identifying repository link. Code supporting patient retrieval, document construction, LLM inference, and evaluation will be made publicly available on GitHub upon publication.

\section*{Competing interests}

The authors declare no competing interests.

\clearpage
\twocolumn
\raggedbottom
\appendices
\section{Patient Document Template}
\label{app:patient_document}

Following Zhu et al. \cite{zhu2024prompting}, patient event sequences were rendered using the following feature-level frame:

\noindent\fbox{%
\begin{minipage}{\dimexpr\columnwidth-2\fboxsep-2\fboxrule\relax}
\small\ttfamily\raggedright
Input information of a patient:\\
The patient's longitudinal EHR contains events recorded at \{TIME LIST\}.\\
Details of the clinical features are as follows:\\[3pt]
- \{FEATURE\} (Code: \{VOCABULARY/CODE\}; Unit: \{UNIT\}):\\
{}[\{RELATIVE TIME\}: \{VALUE\}, ...]
\end{minipage}}

\section{LLM Prompt Templates}
\label{app:prompts}

Following prior clinical prediction studies that report the model role, task, clinical context, and output specification \cite{zhu2024prompting}, we provide abridged templates for the two prediction routes below. Both routes used the system prompt: \texttt{You are a clinical outcome prediction model. Answer using only the evidence provided.} The task question was ``Based on information available through 24 hours after admission, will this hospital stay last at least 7 days?'' for LongLOS and ``Based on information available through 24 hours after admission, will this patient subsequently be transferred to the ICU during this admission?'' for ICUTransfer.

\par\medskip
\noindent\textit{Patient document only.}\par\nobreak\smallskip
\noindent\fbox{%
\begin{minipage}{\dimexpr\columnwidth-2\fboxsep-2\fboxrule\relax}
\small\ttfamily\raggedright
\# Clinical Prediction Task\\
\{TASK QUESTION\}\\[3pt]
\# Current Patient EHR\\
\{CURRENT PATIENT DOCUMENT\}\\[3pt]
\# Output Instruction\\
Answer the clinical prediction question. Return exactly\\
`Final Answer: Yes` or `Final Answer: No`.
\end{minipage}}

\newpage
\noindent\textit{Patient document with full similar patient context.}\par\nobreak\smallskip
\noindent\fbox{%
\begin{minipage}{\dimexpr\columnwidth-2\fboxsep-2\fboxrule\relax}
\small\ttfamily\raggedright
\# Clinical Prediction Task\\
\{TASK QUESTION\}\\[3pt]
\# Current Patient EHR\\
\{CURRENT PATIENT DOCUMENT\}\\[3pt]
\# Retrieved Similar Patients\\
For each similar patient $i=1,\ldots,5$:\\
\quad Retrieval information: cosine similarity \{$s_i$\}.\\
\quad Known outcome: \{TASK-SPECIFIC OUTCOME$_i$\}.\\
\quad \{SIMILAR PATIENT DOCUMENT$_i$\}\\[3pt]
\# Output Instruction\\
Answer the clinical prediction question. Return exactly\\
`Final Answer: Yes` or `Final Answer: No`.
\end{minipage}}

\section{Retriever Implementation Details}

\begin{table}[!ht]
\caption{Retriever implementation settings.}
\label{tab:retriever_settings}
\centering
\small
\begin{tabular}{@{}p{0.28\columnwidth}p{\dimexpr0.72\columnwidth-2\tabcolsep\relax}@{}}
\toprule
\textbf{Setting} & \textbf{Configuration} \\
\midrule
EHR data conversion & MIMIC-IV v2.2 converted with \path{meds_etl.mimic} v0.3.11 to MEDS schema v0.3.3 \\
Structured EHR backbone & \path{StanfordShahLab/mamba-tiny-16384-clmbr} \\
Retriever adaptation & Full encoder adapted independently for each task using 264,926 labeled admissions \\
CLMBR optimization & Batch size 3; gradient accumulation 16; learning rate $2\times10^{-5}$ \\
Text-retrieval backbone & \path{UFNLP/gatortron-base} \cite{yang2022gatortron} \\
Text-retrieval adaptation & Full encoder adapted independently for each task using 264,926 labeled admissions \\
\bottomrule
\end{tabular}
\end{table}

\clearpage

\begingroup
\twocolumn
\raggedbottom
\IEEEtriggercmd{\newpage}
\IEEEtriggeratref{17}
\bibliographystyle{IEEEtran}
\bibliography{references}
\clearpage
\endgroup

\end{document}